\documentclass[conference]{IEEEtran}
\IEEEoverridecommandlockouts \usepackage{times}

\usepackage[numbers,sort&compress]{natbib}
\usepackage{multicol}
\usepackage{graphicx}
\usepackage{booktabs}
\usepackage{array}
\usepackage{amssymb}
\usepackage{pifont}
\usepackage{xcolor}
\usepackage{tikz}
\usetikzlibrary{arrows.meta,positioning,fit,calc,backgrounds}
\newcommand{\cmark}{\textcolor{green!55!black}{\large\ding{51}}}\newcommand{\xmark}{\textcolor{red!75!black}{\large\ding{55}}}

\usepackage[bookmarks=true]{hyperref}
\makeatletter
\newcommand{\capmark}{}\let\FB@origmakecaption\@makecaption
\def\FB@figtype{figure}
\long\def\@makecaption#1#2{\FB@origmakecaption{#1}{\ifx\@captype\FB@figtype\capmark\fi#2}}
\makeatother

\hypersetup{hidelinks, pdftitle={FoosBench: A Real-Robot Adversarial Benchmark}, pdfauthor={Adidev Jhunjhunwala, Lorenzo De Sanctis, Richard D. Milvenan, Teo Maayan, Matthew P So, Abhishek Kishor, Jining Yang, Carina Flaxer, Nicholas Assaderaghi, George Wang, Eytan Abramowitz, Supanart Barnsongkit, Favour Oluwanifemi Atewologun, Leo Sun, Judah Goldfeder, Hod Lipson}}

\usepackage{eso-pic}
\makeatletter\begin{document}

\title{FoosBench: A Real-Robot Adversarial Benchmark}

\author{\IEEEauthorblockN{\fontsize{10.9}{13.4}\selectfont Adidev Jhunjhunwala\textsuperscript{*}, Lorenzo De Sanctis, Richard D. Milvenan, Teo Maayan, Matthew P So, Abhishek Kishor,\\ Jining Yang, Carina Flaxer, Nicholas Assaderaghi, George Wang, Eytan Abramowitz, Supanart Barnsongkit,\\ Favour Oluwanifemi Atewologun, Leo Sun, Judah Goldfeder, Hod Lipson}
\IEEEauthorblockA{Creative Machines Lab, Columbia University, New York, NY, USA}}

\makeatletter\def\@IEEEauthorblockconfadjspace{-0.9em}\g@addto@macro\@maketitle{\vspace{-10pt}}\makeatother
\AddToShipoutPictureBG*{\AtTextLowerLeft{\put(0,-7){\rule{0.4\columnwidth}{0.4pt}}\put(0,-17){\footnotesize\textsuperscript{*}Corresponding author: \texttt{aj3337@columbia.edu}}}}

\maketitle

\begin{abstract}
Can vision-language-action (VLA) models act effectively in dynamic and strategic environments under real-time constraints? We present FoosBench, a benchmark built on a real foosball table with an independent robot on each side, designed to run for long periods without any human intervention. Most benchmarks test VLAs with robots that work alone and objects that stand still, and are limited in how well they measure performance in the real world, which requires the ability to react quickly to unforeseen changes. Foosball, a fast-paced, dynamic game with a reactive opponent, is a natural testbed for these difficult aspects of real-life action, while still having well-defined success criteria. We measure success with two components. \textit{Open Play} ranks policies by Elo rating from full games. In \textit{Simon Says}, a policy must demonstrate its ability to carry out complex instructions given in language. Both components run on our physical table without human supervision, which is enabled by our two independent robots, an automatic referee and a ball return system.
\end{abstract}

 \section{Introduction}
\label{sec:introduction}

\begin{table*}[t]
\centering
\caption{FoosBench against related benchmarks and systems}
\label{tab:comparison}
\footnotesize
\renewcommand{\arraystretch}{1.05}
\setlength{\tabcolsep}{3.5pt}
\begin{tabular}{@{}lcccccc>{\raggedright\arraybackslash}p{0.35\textwidth}@{}}
\toprule
 & Real & Adver- & Dynamic & Runs un- & Language & Diverse & \\
 & hardware & sarial game & (latency) & attended & tasks & scenes & What it is\\ \midrule
LIBERO~\cite{liu2023libero} & \xmark & \xmark & \xmark & -- & \cmark & \cmark & Simulated tabletop tasks, given in language.\\
SimplerEnv~\cite{li2024simplerenv} & \xmark & \xmark & \xmark & -- & \cmark & \xmark & Simulated copies of real setups, to predict real results.\\
RoboArena~\cite{atreya2025roboarena} & \cmark & \xmark & \xmark & \xmark & \cmark & \cmark & Real robots compared in pairs by people, then ranked.\\
AutoEval~\cite{zhou2025autoeval} & \cmark & \xmark & \xmark & \cmark & \cmark & \xmark & Real arms tested around the clock, self-resetting.\\
DynamicVLA~\cite{xie2026dynamicvla} & \cmark & \xmark & \cmark & \xmark & \cmark & \cmark & VLAs grasping slowly moving objects, sim and real.\\
Air Hockey Challenge~\cite{liu2024airhockey} & \cmark & \cmark & \cmark & \xmark & \xmark & \xmark & Robot air hockey contest, in simulation then real.\\
KlaskTron~\cite{ramachandran2026klasktron} & \cmark & \cmark & \cmark & \cmark & \xmark & \xmark & Real Klask game and twin, for competing RL agents.\\
Learning to Play Foosball~\cite{moos2024foosball} & \cmark & \cmark & \cmark & \xmark & \xmark & \xmark & Real foosball table, only the goalkeeper rod automated.\\ \midrule
\textbf{FoosBench (ours)} & \cmark & \cmark & \cmark & \cmark & \cmark & \xmark & Whole table automated; simulator; language tasks.\\
\bottomrule
\end{tabular}
\end{table*}

Vision-language-action (VLA) models~\cite{brohan2023rt2,kim2024openvla,black2024pi0,pi05_2025} are a widely studied approach to general-purpose robot control~\cite{ma2026vlasurvey}, and are commonly compared on a small number of simulated benchmarks~\cite{liu2023libero,li2024simplerenv}. These benchmarks have a lot in common: the robot works alone, the objects stay still until the robot moves them, and the instructions come from a fixed list. A score on such a benchmark therefore tells us how a model performs under perfect conditions, but not how it performs in the dynamic real world.

Recent studies have changed these conditions one at a time~\cite{xie2026dynamicvla,liu2024airhockey}, and in each case performance dropped. When the objects move, the best existing VLAs succeed on at most 14\% of simulated tasks~\cite{xie2026dynamicvla}, and policies that do not plan for their own response time get worse as latency grows~\cite{black2025rtc,tang2025vlash}. When the tasks change, models that score above 90\% on a standard task list drop to near zero on held-out versions of the same tasks, in which the objects are moved or the task is altered a little~\cite{zhou2025liberopro}. When the test moves from simulation to a real robot, policies that win in simulation can play much worse on the real machine~\cite{liu2024airhockey}. Each of these effects has been studied on its own, but we know of no benchmark that tests them together on real hardware.

Studying these conditions together calls for a task that has all of them and can be run and scored many times without any human intervention. Foosball is played in real time against an opponent, with eight rods that each slide and turn. We can use the same table for a wide range of instructions. A simple one asks for a shot, and a harder one asks for a pass between two named rods and then a shot off a chosen wall. It is also a closed and standard game: the rules and certified tables are standardized by the International Table Soccer Federation (ITSF)~\cite{itsf2024rules}, the field is in full view of cameras above it, and the outcome of a game is a score. It suits VLAs in particular: a policy must see the game through a camera, tie an instruction to the rods, walls and opponents in view, and act in time for a moving ball. Manipulation may be the more important skill for robots in the real world, but manipulation benchmarks are hard to build, hard to reset~\cite{zhou2025autoeval} and hard to make dynamic, and foosball is dynamic by nature.

\begin{figure}[!t]
\renewcommand{\capmark}{}\centering
\includegraphics[width=\columnwidth]{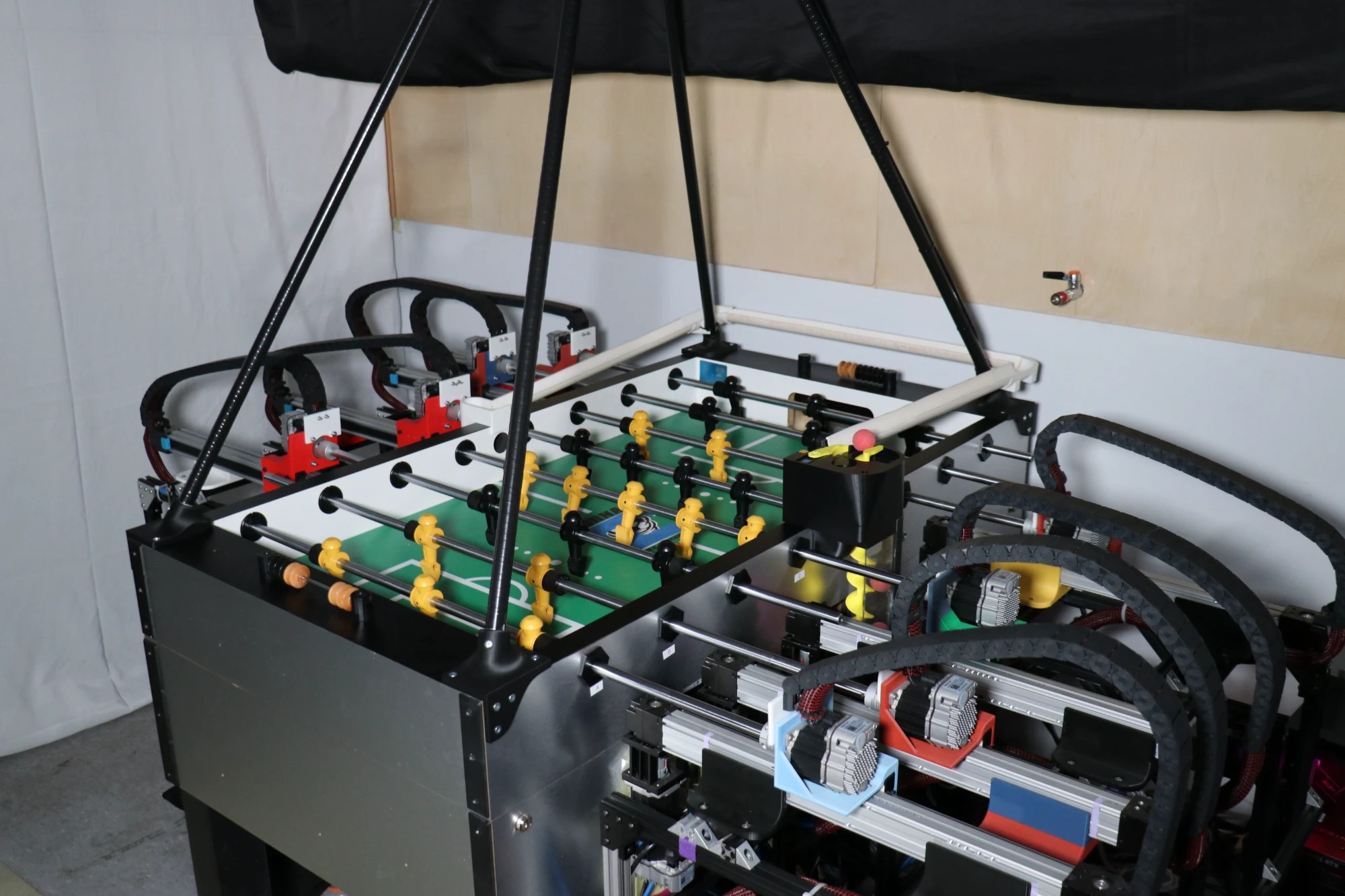}
\caption{The FoosBench table: both sides controlled by purpose-built robots, with stereo low-latency cameras overhead. Policies play games against an opponent in real time (\emph{Open Play}) or follow diverse instructions (\emph{Simon Says}).}
\label{fig:teaser}
\end{figure}
 We present FoosBench, a real foosball table with two independent robots, one on each side, and a digital twin calibrated to mimic it (Fig.~\ref{fig:teaser}). In \emph{FoosBench Open Play}, any policy, from a VLA to a scripted controller, plays full games against other entries and is ranked by Elo rating. In \emph{FoosBench Simon Says}, a language-conditioned policy is given an instruction, such as to steal an incoming pass from a named rod and then score against a reactive opponent, and is scored on whether it does exactly that. Both components run in real time, so the game does not pause while a model computes its next action, and each policy runs on its own computer, an Edge compute device or a Full desktop (Fig.~\ref{fig:system}). All parts of our pipeline are already working: we have trained a diverse set of policies in simulation, run them on the real table in full robot-against-robot games under an automatic referee, and recorded data from both the simulator and the real table.

Our contributions are:
\begin{itemize}
\setlength{\itemsep}{0pt}\setlength{\parskip}{0pt}
\item two components of a benchmark, \textit{Open Play} and \textit{Simon Says}, that test play against a set of adversarial opponents and language-conditioned instruction following on diverse held-out tasks, both under real-time limits (Sec.~\ref{sec:benchmarks});
\item a real table with two independent robots and a calibrated simulator, both used through the same harness (Sec.~\ref{sec:methodology});
\item a rating method that uses the simulator to place a new policy and real games to settle its rating, with real and simulated datasets to be released (Secs.~\ref{sec:op} and~\ref{sec:data}).
\end{itemize}
 \section{Related Work}
\label{sec:related_work}

\paragraph{Benchmarks for VLAs} VLAs are usually compared on simulated manipulation suites such as LIBERO\ and CALVIN~\cite{liu2023libero,mees2022calvin}, where the task list is fixed and the simulation pauses while the policy computes its action~\cite{li2026robodyna}, and high scores on such lists can come largely from memorizing them~\cite{zhou2025liberopro}. More recent benchmarks check simulated rankings against real robots~\cite{li2024simplerenv}, rank policies by pairwise comparison on real robots~\cite{atreya2025roboarena}, and run real-robot evaluation with almost no human help~\cite{zhou2025autoeval}. FoosBench applies all three ideas to a task that is played in real time against an opponent.

\paragraph{Real-time and dynamic VLAs} Several methods let a VLA keep acting while it computes its next action~\cite{black2025rtc,tang2025vlash,dong2026realtimeexpoft}, and DynamicVLA~\cite{xie2026dynamicvla} adds a benchmark of moving objects. Recent work has also begun to test VLAs in changing scenes in simulation~\cite{li2026robodyna}. Their evidence comes from simulated suites, slowly moving objects or a few chosen tasks, and none of them tests a policy against an opponent.

\paragraph{Robot games} Table tennis~\cite{dambrosio2025tabletennis,dambrosio2023tabletennis}, air hockey~\cite{liu2024airhockey}, KlaskTron~\cite{ramachandran2026klasktron} and robot soccer~\cite{haarnoja2024soccer} are fast games in which a real robot faces an opponent, with policies trained in simulation. Robotic foosball goes back to KiRo~\cite{weigel2003kiro}, and later work includes real tables with automated rods~\cite{deblasi2021kicker,moos2024foosball,rohrer2021foosball} and simulated foosball for reinforcement learning~\cite{derstroff2026relative,so2025foosball}. All of these policies are controllers built for one game. None takes a language instruction, and we know of no foosball system that pairs a calibrated simulator with a real table that has an independent robot on each side (Table~\ref{tab:comparison}).

 \section{Methodology}
\label{sec:methodology}

\subsection{Real Table}
\begin{figure}[t]
\renewcommand{\capmark}{}\centering
\newcommand{\hwlabel}[1]{\node[anchor=north west,fill=white,fill opacity=0.85,text opacity=1,inner sep=1.5pt,
  font=\footnotesize] at (img.north west) {#1};}
\newcommand{\hwpanelh}[3]{\begin{tikzpicture}[baseline=(img.south)]
\node[inner sep=0,anchor=south west] (img) at (0,0) {\includegraphics[height=#3]{figures/photos/#1}};
\hwlabel{#2}\end{tikzpicture}}
\newcommand{\hwpanelw}[3]{\begin{tikzpicture}[baseline=(img.south)]
\node[inner sep=0,anchor=south west] (img) at (0,0) {\includegraphics[width=#3]{figures/photos/#1}};
\hwlabel{#2}\end{tikzpicture}}
\newlength{\hwcw}\setlength{\hwcw}{\columnwidth}\begin{tikzpicture}[baseline=(img.south), x=0.36\hwcw/1025, y=-0.36\hwcw/1025,
  hwtag/.style={fill=white, draw=black, line width=0.3pt, inner sep=1pt, font=\footnotesize},
  hwline/.style={draw=white, line width=0.8pt, dash pattern=on 2.4pt off 1.6pt, rounded corners=5pt}]
\node[inner sep=0,anchor=north west] (img) at (0,0) {\includegraphics[height=0.36\hwcw]{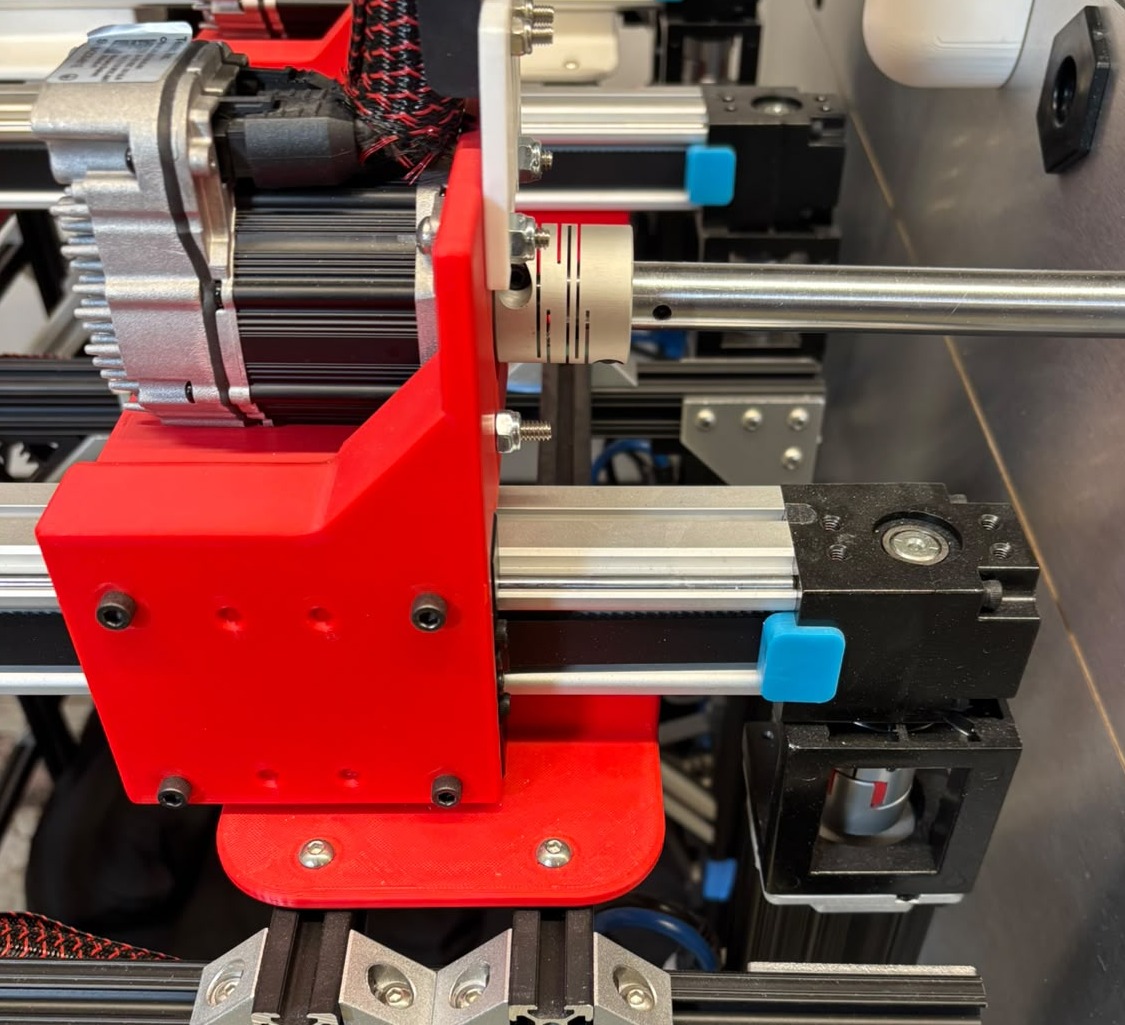}};
\hwlabel{(a)}
\draw[hwline] (26,20) rectangle (448,432);
\draw[hwline] (736,698) rectangle (1030,968);
\node[hwtag, anchor=north] at (237,446) {$A_R$};
\node[hwtag, anchor=south east] at (722,968) {$A_T$};
\end{tikzpicture}\hfill
\hwpanelh{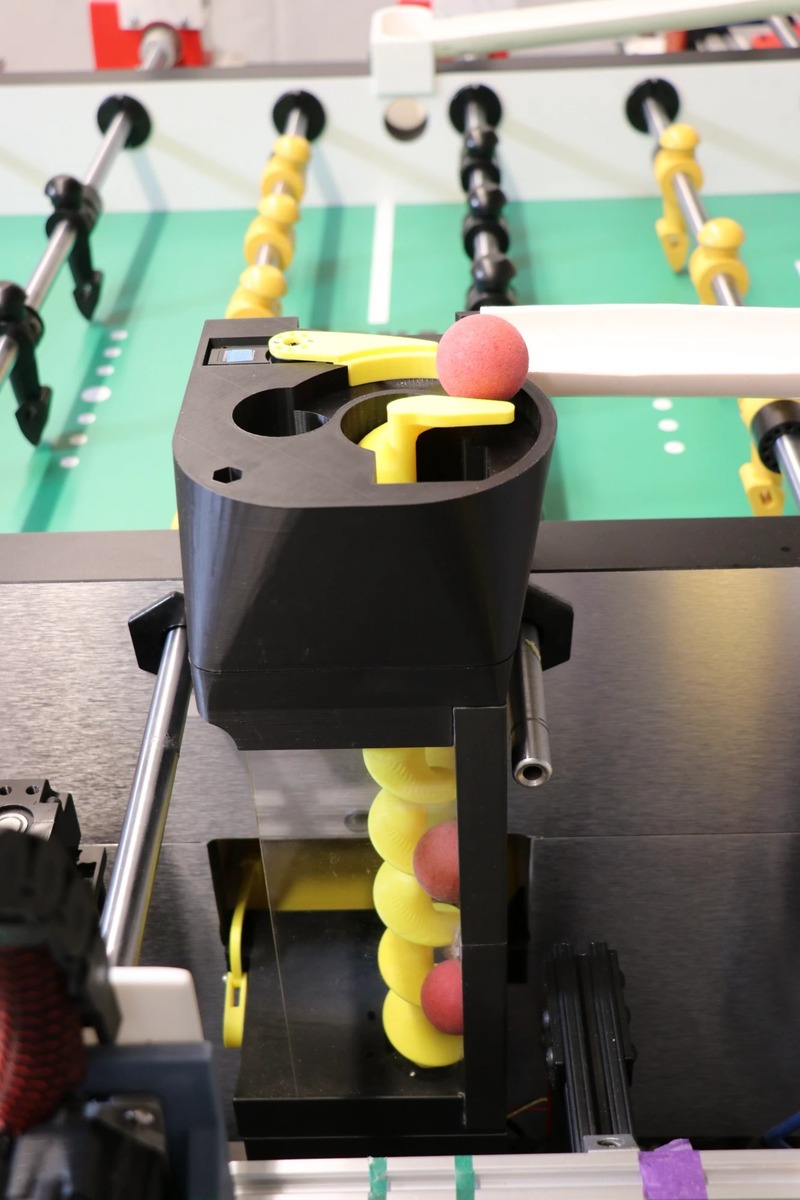}{(b)}{0.36\hwcw}\hfill
\begin{tabular}[b]{@{}c@{}}\hwpanelw{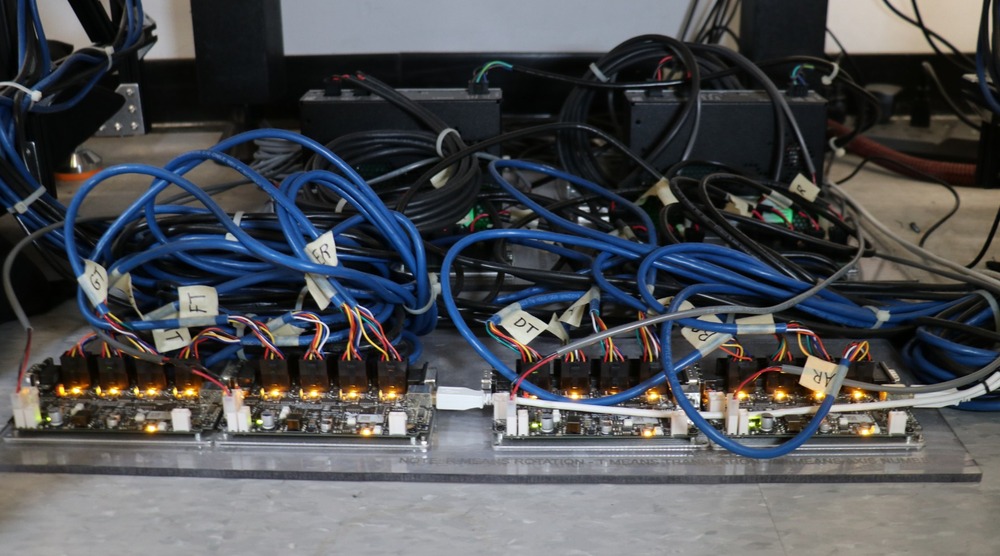}{(c)}{0.335\hwcw}\\[2pt]
\hwpanelw{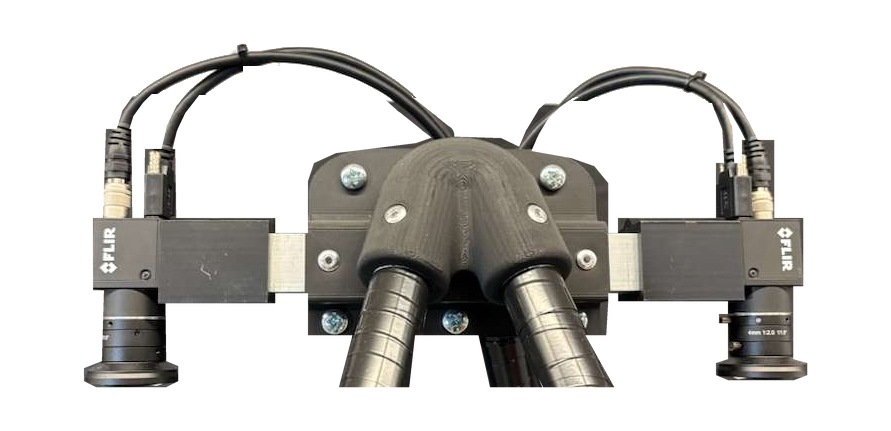}{(d)}{0.335\hwcw}\end{tabular}
\caption{Hardware: (a) each rod has a rotational actuator $A_R$ and a linear actuator $A_T$; (b) an auger returns the balls to the table; (c) the motor driver boards; (d) the hardware-synchronized stereo cameras above the field.}
\label{fig:hardware}
\end{figure}
 \begin{table}[!b]
\centering
\caption{Main hardware components of FoosBench.}
\label{tab:hardware}
\small\renewcommand{\arraystretch}{1.15}
\begin{tabular}{@{}l>{\raggedright\arraybackslash}p{0.74\columnwidth}@{}}
\toprule
Table & TORNADO (Valley Dynamo LP), ITSF-certified\\
Motors & 16 Teknic ClearPath-SC servos; one rotational and one linear actuator per rod\\
Cameras & 2 FLIR Blackfly~S, 0.4 megapixels; stereo pair above the field, 400 frames per second\\
Microphones & 4 R\o{}de Lavalier~II, one per corner of the table\\
Edge & NVIDIA Jetson Orin NX; 8-core 2.0\,GHz CPU, 16\,GB memory shared by CPU and GPU\\
Full & NVIDIA RTX 5090, 32\,GB GPU memory; AMD Ryzen~9 9950X3D, 16 cores, up to 5.7\,GHz; 64\,GB RAM\\
Control & position and velocity targets for the 8 axes of each robot\\
\bottomrule
\end{tabular}
\end{table} \begin{figure*}[t]
\renewcommand{\capmark}{}\centering
\newcommand{\sysasset}[1]{figures/system_assets/#1}
\begin{tikzpicture}[x=1cm, y=1cm, font=\small\bfseries, line width=0.5pt, line cap=round,
  >={Latex[length=4.5pt, width=3.6pt]},
  img/.style={inner sep=0pt, outer sep=0pt},
  box/.style={draw, fill=white, rectangle, align=center, inner sep=3pt, minimum height=0.62cm},
  lab/.style={inner sep=1pt, align=center},
  mic/.style={draw, circle, fill=white, minimum size=0.34cm, inner sep=0pt}]
\path[use as bounding box] (0,-0.42) rectangle (18.0,7.45);

\node[img, anchor=south] (table) at (9.204,1.76) {\includegraphics[width=7.08cm]{\sysasset{table_body_newphoto_04Dec_v2.jpg}}};
  \node[img, anchor=north] (simimg) at (9.0,1.64) {\includegraphics[width=2.89cm]{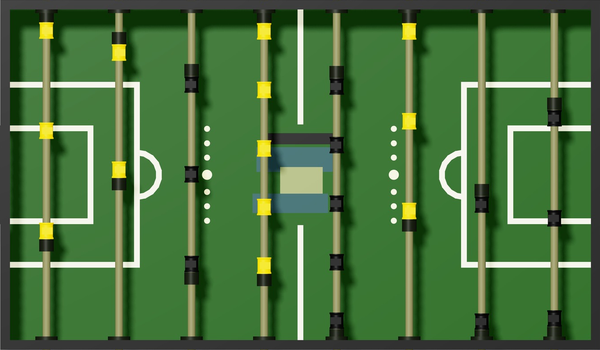}};\node[lab, anchor=north] at ([yshift=-0.10cm]simimg.south) {Simulator};
  \node[lab] at (9.0,2.40) {Real table};\node[lab, anchor=south] at (6.62,4.26) {Robot A};
  \node[lab, anchor=south] at (11.57,4.26) {Robot B};
\node[mic] (micFL) at (8.26,4.04) {};
  \node[mic] (micFR) at (9.91,4.02) {};
  \node[mic] (micNL) at (7.69,3.38) {};
  \node[mic] (micNR) at (10.32,3.38) {};
  \foreach \n in {micFL, micFR, micNL, micNR}
    \node[img] at (\n.center) {\includegraphics[width=0.26cm]{\sysasset{lavalier_mic.png}}};

\node[box, minimum width=3.2cm] (H) at (9.0,7.10) {Game server};
\node[img] (cam) at (9.0,5.55) {\includegraphics[height=1.06cm]{\sysasset{stereo_cameras.png}}};
  \node[lab] (camlab) at (9.0,6.4) {Stereo cameras};
  \node[lab] (aud) at (6.200,6.4) {Audio interface};
  \node[lab] (brlab) at (11.800,6.4) {Ball return};
  \node[img, anchor=south west] (brimg) at (11.134,4.925) {\includegraphics[height=1.25cm]{\sysasset{ball_return_top_open_cut_bold2_04Dec.png}}};
\draw[yellow!90!orange, line width=0.9pt, dash pattern=on 2.6pt off 1.8pt, line join=round] plot[smooth cycle, tension=0.5] coordinates {(11.999,5.773) (11.841,5.782) (11.651,5.782) (11.557,5.807) (11.462,5.842) (11.399,5.870) (11.380,5.912) (11.405,5.962) (11.462,5.987) (11.541,5.987) (11.620,5.962) (11.715,5.915) (11.809,5.880) (11.904,5.836) (11.983,5.804)};
\draw[->] (12.131,5.926) -- (12.384,5.926);
\draw[line width=1.7pt, -{Latex[length=5.6pt, width=4.8pt]}] (11.803,5.676) -- (11.564,5.560);
  \draw[white, line width=0.8pt, -{Latex[length=4.2pt, width=3.3pt]}] (11.793,5.671) -- (11.570,5.563);
  \draw (H.south) -- (camlab.north);
  \draw ([xshift=-1.0cm]H.south) |- (6.200,6.69) -- (aud.north);
  \draw ([xshift=1.0cm]H.south) |- (11.800,6.69) -- (brlab.north);

\foreach \n in {micFL, micFR, micNL, micNR}{
    \draw[white, line width=1.4pt, line cap=butt] (\n.north) -- (\n.north |- 0,4.26);
    \draw (\n.north) -- (\n.north |- 0,4.72);}
  \draw (micNR.north |- 0,4.72) -| (aud.south);

\newcommand{\ctrlcard}[1]{\draw (0.30,0.55) rectangle (3.20,5.05);
    \node[lab, anchor=north west] at (0.40,4.97) {Controller #1};
    \node[img] at (1.25,3.75) {\includegraphics[width=1.50cm]{\sysasset{edge_computer.jpg}}};
    \node[lab, anchor=west] at (2.05,3.75) {Edge};
    \node[lab] at (1.75,2.50) {or};
    \node[lab, anchor=west] at (0.40,1.85) {Full};
\node[img, anchor=south east] (gpu) at (3.13,0.67) {\includegraphics[width=1.94cm, trim=160 250 150 265, clip, angle=180]{\sysasset{gpu_card.pdf}}};
    \node[img, anchor=south east] (cpu) at ([xshift=-0.06cm, yshift=0.027cm]gpu.south west) {\includegraphics[width=0.74cm]{\sysasset{cpu_ryzen.png}}};
  }
\ctrlcard{A}
  \node[box, minimum width=1.45cm] (HA) at (4.43,3.30) {Harness};
  \draw (3.20,3.75) -- (3.42,3.75) -- (3.42,1.08) -- (3.20,1.08);
  \draw (3.42,3.30) -- (HA.west);
  \draw (HA.east) -- (5.72,3.30);
  \draw[->] (H.west) -| (0.06,2.55) -- (0.30,2.55);
  \draw (HA.south) |- (simimg.west);

\begin{scope}[xshift=14.50cm]\ctrlcard{B}\end{scope}
  \node[box, minimum width=1.45cm] (HB) at (13.62,3.30) {Harness};
  \draw (14.80,3.75) -- (14.58,3.75) -- (14.58,1.08) -- (14.80,1.08);
  \draw (14.58,3.30) -- (HB.east);
  \draw (HB.west) -- (12.70,3.30);
  \draw[->] (H.east) -| (17.94,2.55) -- (17.70,2.55);
  \draw (HB.south) |- (simimg.east);
\end{tikzpicture}
\caption{System overview. The game server reads the stereo cameras and the microphones, runs the referee and the ball return, and serves each controller, which runs on an Edge or a Full computer. Each controller acts on its own robot independently through a harness, and the same harness is used to train or test a policy in the simulator.}
\label{fig:system}
\end{figure*}
 \label{sec:real}
\label{sec:hardware}
The real table is an ITSF-certified TORNADO foosball table with a purpose-built robot on each side (Fig.~\ref{fig:hardware}, Table~\ref{tab:hardware}). Each robot moves its four rods with one rotational and one linear actuator per rod. A calibrated pair of cameras above the field records the game at 400 frames per second, and the video goes both to the game server, which uses it to track the ball and referee the game, and to the two controllers. Each robot's policy runs on its own independent controller, which can be either the \emph{Edge} or the \emph{Full} computer, so that the same policy can be tested with a small and a large compute budget.

The table runs trials continuously without any human intervention. In bench tests the stereo tracker located a moving ball to within 0.6\,mm across the table at speeds up to 15\,m/s, and the referee calls a goal when the ball is seen past the goal line or disappears while moving fast toward it, after which the rods are lowered briefly to confirm the goal. A custom-built automatic ball return (Fig.~\ref{fig:hardware}b) collects each ball below the field, lifts it with an auger, and serves it on the yellow or the black side, as the ITSF rules require. When the ball leaves the table or stops in a dead zone, where no figure can reach it, play restarts under the ITSF rules with another ball.

\subsection{Simulator}
\label{sec:simulator}

The simulator is a copy of the real table built in Newton~\cite{newton2025}. It runs many tables in parallel on one GPU, applies the same ITSF rules and referee as the real table, and can optionally add the sensing and motor delays of the real table to increase realism. We calibrated each part of the simulator against recordings of the real table, including the motion of the rods, the rolling, sliding and wall bounces of the ball, and the kicks, and we tuned nothing to the outcome of games. On 640 paired real and simulated rod movements, all 16 of our criteria pass, and a quarter turn at full speed settles in 46.2\,ms on the table and 46.0\,ms in simulation. For policies that take camera images, the simulator renders both camera views.

\subsection{Harness}
\label{sec:harness}
We use a consistent harness to interact with the real table or the simulator, so the same policy runs unchanged on both (Fig.~\ref{fig:system}). At each step, a policy receives the images from both cameras and, on the real table, can also use the sound from the microphones. A policy may also use the tracked position and velocity of the ball and the measured positions of the rods, although it will then be tagged as not end-to-end. The action is a position and velocity target for each of the robot's eight axes: the translation and the rotation of each of its four rods. The motor drivers carry out these targets within fixed torque and speed limits. For a restart the harness takes control of all 16 actuators and uses a deterministic policy to place the ball as the rules require, and a flag in each observation tells the policies whether the ball is in play.

The harness runs at a fixed rate and does not pause for a policy to finish computing. If a policy has no new action, or chunk of actions, ready by the next step, its previous action or chunk stays in force, so the time a model takes to compute becomes a delay in its reactions. In simulation we will apply the same delay, using each policy's measured inference time. Because this delay depends on the computer, each component is scored separately on the Edge and Full computers, and a policy may use only the computer it is scored on. An entry is submitted as an archive with the trained policy and instructions to run it, and properties such as end-to-end or modular design are shown as labels on the leaderboard.

\subsection{Data Collection Pipeline}
\label{sec:data}

We record games between learned and scripted policies on the real table and in the simulator. Every recording holds the camera video, each policy's observation and action at every step, and the referee's events. The real table adds sound, ball tracking at the camera rate and motor encoder readings, and the simulator adds the true state of the ball and the rods.

We label the moves in each recording. A labeler works out which rod and figure touched the ball, and where and when. The recording is cut into pieces at these touches, and each piece is described by a filled-in template, for example ``pass from the 5-bar to the 3-bar''. Because games do not contain every move, we add drills played by scripted controllers, such as a ``shot into the goal off a side wall'', each stored with the description it was scripted from. The result pairs video, state, actions and language in a consistent format for real and simulated data, and both datasets will be released.

 \section{FoosBench Components}
\label{sec:benchmarks}
\begin{table}[t]
\centering
\caption{The two FoosBench components}
\label{tab:benchmarks}
\small\renewcommand{\arraystretch}{1.3}
\begin{tabular}{@{}l>{\centering\arraybackslash}p{0.34\columnwidth}>{\centering\arraybackslash}p{0.42\columnwidth}@{}}
\toprule
 & \textit{Open Play} & \textit{Simon Says}\\ \midrule
Goal & win full games & follow instructions\\
Rules & ITSF & ITSF variant\\
Input & video and/or states & video + instruction\\
Score & Elo rating & corrected success rate\\
Opponent & rated policies & static to trained, or none\\
Episode & game to five & short task or full point\\
Tests & real-time strategy & unseen combinations\\
\bottomrule
\end{tabular}
\end{table}
 \colorlet{eloacc}{orange!90!black}   \colorlet{eloaccfill}{orange!35}
\colorlet{elogray}{black!12}
\begin{figure}[!b]
\centering
\begin{tikzpicture}[x=1cm, y=1.8cm, font=\footnotesize, line width=0.5pt, >={Stealth[length=4.5pt, width=3.5pt]}, line cap=butt]
  \def\eloH{2.7}\def\N{3.7}\def\eloT{3.05}   \begin{scope}
  \clip (0,0) rectangle (\N,\eloT);
  \fill[elogray] (0,3.3) .. controls (1.9,3.45) and (1.95,1.33) .. (\N,1.46) -- (\N,1.24)
                 .. controls (2.2,1.24) and (2.3,0.0) .. (0,0) -- cycle;
  \draw (0,3.3) .. controls (1.9,3.45) and (1.95,1.33) .. (\N,1.46);
  \end{scope}
  \draw (0,0) .. controls (2.3,0.0) and (2.2,1.24) .. (\N,1.24);
\def\W{0.36818}   \foreach \k/\cy/\cp in {0/1.350/1.350, 1/1.280/1.350, 2/1.230/1.280, 3/1.275/1.230, 4/1.240/1.275, 5/1.265/1.240,
                          6/1.285/1.265, 7/1.270/1.285, 8/1.282/1.270, 9/1.274/1.282, 10/1.274/1.274} {
    \pgfmathsetmacro{\xa}{\N+\W*\k}\pgfmathsetmacro{\xb}{\xa+\W}
    \pgfmathsetmacro{\h}{0.11*0.851^\k}
    \fill[eloaccfill] (\xa,\cy-\h) rectangle (\xb,\cy+\h);
    \draw (\xa,\cy+\h) -- (\xb,\cy+\h);
    \draw (\xa,\cy-\h) -- (\xb,\cy-\h);
    \ifnum\k>0
      \pgfmathsetmacro{\hp}{0.11*0.851^(\k-1)}
      \draw (\xa,\cp+\hp) -- (\xa,\cy+\h);
      \draw (\xa,\cp-\hp) -- (\xa,\cy-\h);
      \pgfmathsetmacro{\r}{min(0.05,0.75*\h*1.8)}
      \fill[eloacc] (\xa,\cy) circle (\r cm);
    \fi
  }
\draw[->] (0,0) -- (0,\eloT+0.1);   \draw (0,0) -- (7.75,0);
  \foreach \y/\t in {0/0,1.35/1000,2.7/2000} {\draw (0,\y) -- (-0.08,\y) node[left, inner sep=1.5pt, font=\small] {\t};}
  \node[rotate=90, inner sep=0pt, font=\small] at (-0.95,1.35) {Elo rating};
  \node[anchor=north, inner sep=2.5pt, font=\small] at (\N/2,0) {simulator games};
  \node[anchor=north, inner sep=2.5pt, font=\small] at ({(\N+7.75)/2},0) {real-table games (final tuning)};
\foreach \yb in {3.755,2.784,1.42} {\node[anchor=south west, inner sep=0pt] at (0.1cm,\yb cm) {\includegraphics[width=1.55cm]{figures/elo_assets/sim_table_rot.png}};}
\foreach \d in {-1,0,1} {\fill (0.875cm,2.554cm+\d*0.11cm) circle (0.032cm);}
  \node[anchor=north, inner sep=1pt, align=center] at (0.875cm,1.37cm) {1,024 tables\\in parallel};
  \node[anchor=south west, inner sep=1pt] at (0.15,\eloT+0.03) {\textbf{Simulator}};
  \draw[dotted, line width=0.8pt] (1.78cm,1.35) -- (\N-0.8,1.35);
\draw (\N,-0.07) -- (\N,2.0);
  \draw[->] (\N-0.8,1.35) -- (\N-0.34,1.35);
  \foreach \y in {0.91,1.07,1.63,1.79} {\draw[fill=white] (\N,\y) ++(-0.07cm,-0.07cm) rectangle ++(0.14cm,0.14cm);}
  \foreach \y in {1.23,1.47} {\draw[fill=eloacc] (\N,\y) ++(-0.07cm,-0.07cm) rectangle ++(0.14cm,0.14cm);}
  \fill (\N,1.35) circle (0.055cm);
  \fill[eloacc] (\N-0.11,1.35) -- ++(-0.2cm,0.1cm) -- ++(0,-0.2cm) -- cycle;   \node[anchor=south east, inner sep=1pt, align=right] at (\N-0.05,1.93) {Nearest\\opponents};
\node[anchor=north east, inner sep=0pt] (rt) at (7.75,\eloT) {\includegraphics[width=2.4cm]{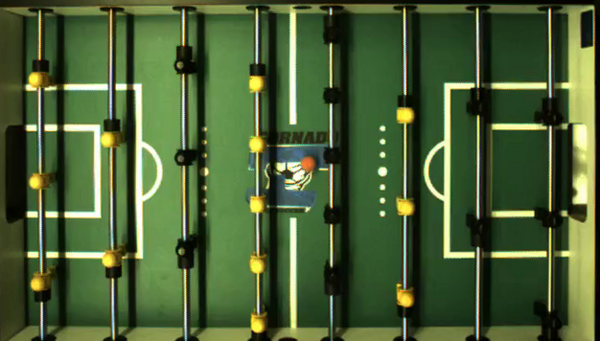}};
  \draw (rt.south west) rectangle (rt.north east);
  \node[anchor=south, inner sep=1pt] at (rt.north |- 0,\eloT+0.03) {\textbf{Real table}};
  \draw[->] (\N+0.2,1.68) to[out=65,in=180] node[pos=0.45, above left, inner sep=1pt] {play} (rt.west |- 0,2.8);
  \draw[->] (rt.west |- 0,2.45) to[out=185,in=75] (\N+\W,1.49);   \node[anchor=north west, inner sep=1pt, align=left] at (\N+1.095,1.93) {result,\\pick again};
\end{tikzpicture}
\caption{Rating a policy in \textit{FoosBench Open Play} (schematic): a coarse search in simulation, then a narrow search on the real table. The funnel shows the range of Elo ratings that the policy being evaluated likely has.}
\label{fig:elo}
\end{figure}

FoosBench has two components, which share a table, a simulator and a harness (Sec.~\ref{sec:harness}), but measure success at different tasks, as summarized in Table~\ref{tab:benchmarks}. \textit{Open Play} ranks policies by how well they decide and adapt in real time against an opponent. A ranking cannot show whether a policy understands what it is asked to do, since a fast policy with no use of language can win games, so \textit{Simon Says} measures whether a policy can act where and when an instruction says.

\subsection{FoosBench Open Play}

\label{sec:op}
In \textit{Open Play}, policies play full games under ITSF rules (Sec.~\ref{sec:real}). This component is architecture-agnostic, and can be attempted by any system that uses the provided inputs and formats its outputs correctly (Sec.~\ref{sec:harness}). This includes end-to-end VLAs, modular pipelines (for example, a segmentation model that finds the ball feeding a reinforcement-learning policy), LLMs connected through the harness, and deterministic controller code. Policies may be trained in simulation and on the real and simulated data that we will release (Sec.~\ref{sec:data}).

\begin{table}[!t]\makeatletter\def\@captype{figure}\makeatother
\centering
\footnotesize
\newcommand{\ssex}[1]{{\fboxsep=1pt\colorbox{orange!35}{#1}}}\newcommand{\ssn}[1]{\tikz[baseline=-0.6ex, x=1cm, y=1cm]\node[anchor=center, circle, draw, inner sep=0.6pt, font=\scriptsize\bfseries]{#1};}\def\ssu{0.0016722\columnwidth}{\bfseries Sample of possible instruction combinations}\par\vspace{3pt}
\setlength{\tabcolsep}{2pt}\renewcommand{\arraystretch}{1.12}
\begin{tabular*}{\columnwidth}{@{}l@{\extracolsep{\fill}}lll@{}}
\toprule
\textbf{Task} & \textbf{Route} & \textbf{Rod} & \textbf{Opponent}\\ \midrule
score & direct & any rod & static: rods down\\
pass to a rod & \ssex{left wall} & 2-bar & static: rods lifted\\
\ssex{pass, then score} & right wall & 5-bar & \ssex{reactive: tracks the ball}\\
steal the ball & a third of a wall & \ssex{3-bar} & dynamic: trained policy\\
hold the ball & own end wall & 3-bar, man 2 & joint control: all 8 rods\\
\multicolumn{1}{@{}c}{$\vdots$} & \multicolumn{1}{c}{$\vdots$} & \multicolumn{1}{c}{$\vdots$} & \multicolumn{1}{c@{}}{$\vdots$}\\
\bottomrule
\end{tabular*}\par
\vspace{8pt}
\begin{tikzpicture}[x=\ssu, y=-\ssu, >={Stealth[length=4pt]},
  stepn/.style={circle, draw=black, fill=white, text=black, inner sep=0.6pt, font=\scriptsize\bfseries},
  rodl/.style={fill=white, draw=black, line width=0.3pt, inner sep=1pt, font=\footnotesize}]
  \node[anchor=north west, inner sep=0] at (0,0) {\includegraphics[width=\columnwidth]{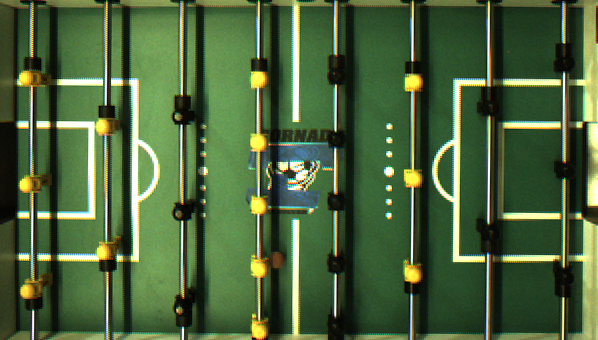}};
\draw[->, line width=1.1pt, orange!90!black] (284,255) -- node[stepn, pos=0.45, below right=1pt and 0pt]{1} (402,183);
  \draw[->, line width=1.1pt, orange!90!black] (417,168) -- (504,7) -- node[stepn, pos=0.13, right=2pt]{2} (580,147);
\node[anchor=north west, fill=white, draw=black, line width=0.4pt, inner sep=2.5pt, text width=0.50\columnwidth, align=left, font=\footnotesize] at (10,10) {\textbf{Instruction:} ``Pass to the 3-bar~\ssn{1}, then score off the left wall~\ssn{2}.''\\ Opponent: reactive, tracks the ball.};
\node[rodl, anchor=south west] at (6,328) {Goalie};
  \foreach \x/\n in {106/2-bar, 258/5-bar, 412/3-bar}
    {\node[rodl, anchor=south] at (\x,328) {\n};}
  \node[rodl, anchor=north east] at (492,12) {Left Wall};
  \node[rodl, anchor=south east] at (590,328) {attacks $\rightarrow$};
\end{tikzpicture}
\vspace{2pt}
\caption{\textit{FoosBench Simon Says}. An instruction combines one value from each column; the shaded values give the example drawn on the overhead camera frame, where yellow is the instructed side and the numbers mark the steps.}
\label{fig:ss}
\end{table}
 \paragraph{Rating}
\textit{Open Play} ranks policies by Elo rating~\cite{elo1978rating}, where a win is defined over a full game according to ITSF rules (to five points). A gap of 100 Elo points means that the stronger policy is expected to win about 64\% of its games against the weaker one. As a fixed reference point, we provide a deterministic bot whose rating is fixed at an Elo of 1000. We first estimate a new policy's Elo rating in simulation. After this, games are run on the real table between pairs of candidates that are expected (in simulation) to score near each other (Fig.~\ref{fig:elo}). The number of real games is not fixed: a policy plays until the standard error of its rating on real games falls below 25 Elo points or a set time limit is reached. The published rating comes from the real games, and the simulator accelerates reaching it.

\subsection{FoosBench Simon Says}
\label{sec:ss}
\begin{figure}[t]
\centering
\includegraphics[width=\columnwidth]{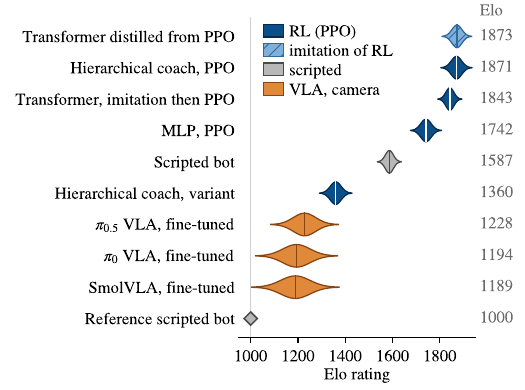}
\caption{Elo ratings from simulated games for different kinds of policies. Each shape is centered on the rating, and its width shows the standard error. The VLAs played fewer games and were fine-tuned on limited simulated and real data, so their ratings are uncertain.}
\label{fig:elo_prelim}
\end{figure}
 Instead of full games, \textit{Simon Says} uses instructed episodes: either full points with a single instructed objective, or short tasks in which one or more balls are served at predetermined positions with a short instruction (Fig.~\ref{fig:ss}). Instructions are generated from a grammar containing the task (for example, ``score'', ``pass to another rod'' or ``intercept a pass''), the acting rod or man (``the 5-bar'', ``the third man on the 5-bar''), the route (direct or off a named wall), and constraints on shot speed, goal zone or timing. Together these give more than 200,000 valid instructions, and about a million tasks once the opponent is chosen. One fifth of the combinations of task, route and rod are held out for testing. Each episode also chooses the opponent, in one of four sets (Fig.~\ref{fig:ss}): static, with the opponent's rods down or lifted out of the way; reactive, moving along a predetermined path or tracking the ball; a trained policy; or joint control, where the policy controls both robots.

Success is verified automatically by determining whether an episode's goal was reached and whether any constraint or rule was violated (for example, ``using only the 5-bar''). This is determined from ball and rod positions: the physics state in simulation, and ball tracking and motor positions on the real table.

Since a model could reach a reasonable success rate by ignoring the text (for example, by always shooting straight at the goal), instructions come in groups that share a starting position but ask for different outcomes (for example, ``score off the left wall'' and ``score off the right wall''), an idea borrowed from the evaluation of language models~\cite{gardner2020contrast}. A policy scores only for doing what it was told and not one of the alternatives: its score is its success rate on the given instruction minus its mean success rate on the other instructions in the group. A model that ignores the instruction therefore scores 0 on average, and one that follows every instruction scores 1. Because an instruction can name a rod, a route and a timing constraint, we also report success for each part, which separates errors in where to act from errors in when.

 \section{Preliminary Results}
\label{sec:preliminary_results}

\paragraph{Every part of the pipeline runs} On the real table, scripted bots, policies trained by reinforcement learning and fine-tuned VLAs have all played full robot-against-robot games under the automatic referee, and these games ran to a finish by themselves. The simulator passes all of our calibration criteria (Sec.~\ref{sec:simulator}), policies trained in it play on the real table through the same harness, and we have recorded games in the format of Sec.~\ref{sec:data}.

\paragraph{First ratings} Fig.~\ref{fig:elo_prelim} shows a first set of Elo ratings from 12{,}222 simulated games between policies of different kinds: scripted bots, policies trained by reinforcement learning or imitation that read the tracked state, and fine-tuned VLAs~\cite{black2024pi0,pi05_2025,shukor2025smolvla} that read camera images. The rating method places all of them on one scale, with the reference bot at 1000. These games were played in simulation without each model's inference time applied, so they show that the rating pipeline works but not yet how these policies compare in real time. The VLAs rate below the other learned policies because the data available to fine-tune them was limited. The other policies improved through self-play, while a VLA first needs data, so building better data is  our main next step.

\paragraph{Delay matters, but the game is strategic} In simulation, a policy playing an exact copy of itself, with one side's actions delayed, saw its share of the goals fall from 0.51 with no delay to 0.36 at a delay of 25 to 50\,ms and 0.26 at 75 to 100\,ms. Latency therefore degrades play, but foosball is also a game of strategy, and this result does not mean that the fastest policy must win. A policy that plans over a longer horizon and corrects its actions quickly, for example a slow VLA paired with a fast correction policy~\cite{dong2026realtimeexpoft,sendai2025a2c2}, may make up for its delay.

 \section{Discussion and Future Work}
\label{sec:expected_insights}

FoosBench is working today. The table plays full robot-against-robot games under an automatic referee without human intervention, the simulator passes all of our calibration criteria, and multiple sets of policies have been rated on one scale. \textit{Open Play} is fully functional, and we are accepting policies and collaborations for it. The finer points of \textit{Simon Says} are still being verified.

Two questions remain open, and the benchmark is built to answer them. The first is how planning and latency balance: delay lowers a policy's share of the goals (Sec.~\ref{sec:preliminary_results}), but a policy that plans further ahead may make up for it. The second is how a policy's \textit{Open Play} rating relates to its \textit{Simon Says} score. We expect VLAs to do moderately well at both, but suspect that the strongest \textit{Open Play} players will be low-latency policies, such as small reinforcement-learning networks or modular pipelines. The policies we rate are a starting point, and we hope that policies submitted by others will soon rate above them.

\paragraph*{Limitations}
FoosBench is one table and one game, so it does not test variety of scenes or action spaces. While manipulation benchmarks test the action space that has come to define Moravec's paradox, we believe that a key part of a VLA's ability to perform in the real world is its ability to plan and act dynamically, and this is the part FoosBench tests.

\section*{Acknowledgments}
{\small We would like to thank the NSF AI Institute in Dynamic Systems (Grant \#2624398) for supporting this work. Generative AI has been used in the preparation of portions of this document, both in manuscript editing as well as in code writing, design, and data analysis.\par}

\renewcommand{\bibfont}{\footnotesize}\bibliographystyle{plainnat}
\bibliography{references}

\end{document}